\documentclass[11pt]{article}

\PassOptionsToPackage{table}{xcolor}
\usepackage[preprint]{acl}
\usepackage{times,latexsym}
\usepackage[T1]{fontenc}
\usepackage[utf8]{inputenc}
\usepackage{microtype}
\IfFileExists{inconsolata.sty}{\usepackage{inconsolata}}{}
\usepackage{amsmath,amssymb,amsthm}
\usepackage{graphicx,float}
\usepackage{booktabs,multirow,array}
\usepackage[normalem]{ulem}

\definecolor{oursbg}{HTML}{EEF4FB}
\definecolor{groupbg}{HTML}{F5F7FA}
\definecolor{refgray}{HTML}{5B6777}
\definecolor{gaincolor}{HTML}{185693}
\definecolor{dropcolor}{HTML}{8C2D2D}
\definecolor{algkw}{HTML}{1F4E79}
\definecolor{algstage}{HTML}{EEF3F9}
\definecolor{algcm}{HTML}{5A6B7C}
\definecolor{algnum}{HTML}{8C96A5}
\definecolor{algrule}{HTML}{D5DCE6}

\newlength{\tablewidth}
\newcommand{\tabsetup}{%
  \centering\footnotesize
  \setlength{\tablewidth}{\linewidth}%
  \setlength{\aboverulesep}{2pt}%
  \setlength{\belowrulesep}{2.2pt}%
  \setlength{\tabcolsep}{2.2pt}%
  \setlength{\extrarowheight}{0.5pt}%
  \renewcommand{\arraystretch}{1.07}%
}
\newcommand{\compacttable}{\renewcommand{\arraystretch}{1.00}}
\newcommand{\smalltablefont}{\fontsize{8pt}{9.5pt}\selectfont}
\newcommand{\checktable}{\smalltablefont\setlength{\tabcolsep}{2pt}}
\newcommand{\densetable}{\checktable\compacttable}
\makeatletter
\newcommand{\fs@aclalgorithm}{%
  \fs@ruled
  \def\@fs@pre{\hrule height\arrayrulewidth\kern2pt}}

\newcommand{\tableband}[2]{%
  \noalign{\begingroup\color{#1}%
  \hrule height\dimexpr\ht\@arstrutbox+\dp\@arstrutbox\relax width#2\relax
  \kern-\dimexpr\ht\@arstrutbox+\dp\@arstrutbox\relax\endgroup}}
\makeatother
\newcommand{\oursrow}{\tableband{oursbg}{\tablewidth}}
\newcommand{\summaryrow}{\tableband{groupbg}{\tablewidth}}
\newcommand{\refval}[1]{\textcolor{refgray}{#1}}
\newcommand{\best}[1]{{\bfseries\boldmath #1}}
\newcommand{\second}[1]{\uline{#1}}
\newcommand{\drop}[1]{\textcolor{dropcolor}{#1}}

\newcommand{\oursname}[1]{\textbf{#1}~\textnormal{\smalltablefont (Ours)}}
\newcommand{\thead}[1]{{\bfseries\boldmath #1}}
\newcommand{\subhead}[1]{\textnormal{#1}}
\newcommand{\tabcite}[1]{\textnormal{\smalltablefont\citep{#1}}}
\newcommand{\rankkey}{\best{Bold} and \second{underline} mark the best and second-best point estimates}

\newcommand{\algkw}[1]{\textcolor{algkw}{\textbf{#1}}}
\newcommand{\algstagehdr}[1]{%
  \par\noindent\colorbox{algstage}{\parbox{\dimexpr\linewidth-2\fboxsep\relax}{\algkw{#1}}}\par\smallskip}
\newcommand{\algln}[1]{\makebox[1.5em][r]{\textcolor{algnum}{\scriptsize #1}}\hspace{.6em}}
\newcommand{\algcm}[1]{\hfill{\scriptsize\textcolor{algcm}{$\triangleright$ #1}}}
\newcommand{\algline}[2]{\par\noindent\hangindent=2.1em\hangafter=1\algln{#1}#2\par}

\floatstyle{aclalgorithm}
\newfloat{algorithm}{t}{loa}
\floatname{algorithm}{Algorithm}

\newcommand{\mname}[1]{\textup{\textsc{#1}}}

\newtheorem{theorem}{Theorem}
\newtheorem{proposition}{Proposition}
\newtheorem{remark}{Remark}

\title{Across Prompts or Within Groups?\\Selective Continuation for Group-Relative Reinforcement Learning}

\author{Xiang Chen \\ Tongji University \And Kong Wang \\ Hunan University}

\begin{document}
\maketitle

% ============================================================================
% ABSTRACT
% ============================================================================
\begin{abstract}
A math model can give the right answer long before it stops writing. With a fixed token budget, should we finish all responses to some prompts or select responses within each group?
We decompose the group-centered policy gradient by how many completions each term requires. This yields an unbiased estimator and a criterion for when finer selection helps.
In a frozen audit of 768 groups of eight math responses, reallocating tokens across prompts reduces gradient mean squared error by 29.50\% relative to \mname{PAIR} at similar cost. A learned prior and one draw per prompt reduce it by 39.04\%. Finer selection reduces the remaining error by 2.54\% (97.5\% CI $[-1.24,6.30]$).
At a 384-token cap, a stratified prior for unboxed responses reduces group-centered residual variance by 13.22\% in replay. Online, we combine one draw per prompt with a binary first-box prior at a 719-token cap. At half budget, our mean accuracy across three seeds exceeds that of full generation by 4.952 percentage points. At full budget we lead both baselines on one seed and trail both on another. A gradient safeguard stops the third run at 73.568\% of budget.
\end{abstract}

\section{Introduction}
\label{sec:intro}

A model solves $2x+3=13$, writes $\boxed{5}$ and continues checking its work. A second response has reached $2x=10$. Giving provisional credit only to the first response puts it half a point above the group mean. The second response now divides by two and also gives the correct answer. The first response loses its advantage without changing a word (Figure~\ref{fig:prefix_example}a in the appendix).

\begin{figure*}[t]
  \centering
  \includegraphics[width=\textwidth]{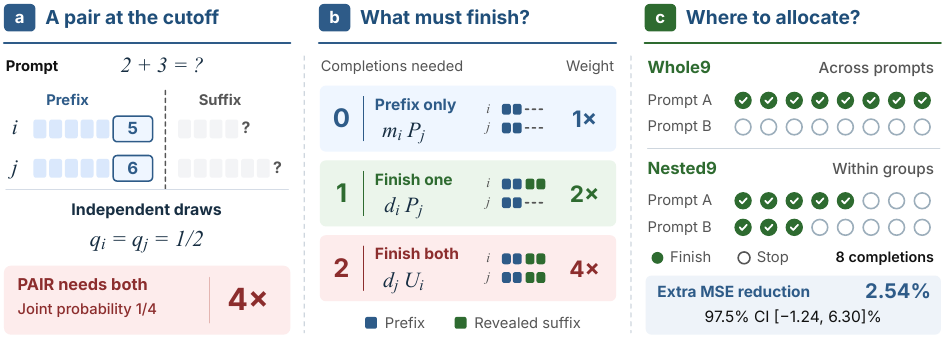}
  \caption{Which responses must finish together? (a) Two independent draws at $1/2$ reveal a pair with probability $1/4$. (b) Weights depend on the number of required completions. Signs and normalization are omitted. (c) Each allocation finishes eight responses. The interval compares Nested9 with Whole9 on 660 sources using a learned prior (Table~\ref{tab:primary_seeds}).}
  \label{fig:motivation}
\end{figure*}

This dependence matters for reinforcement learning with verifiable rewards (RLVR) in mathematics \citep{shao2024deepseekmath,guo2025deepseekr1}. Methods such as GRPO \citep{shao2024deepseekmath} and RLOO \citep{ahmadian2024back} compare responses to the same prompt. A model may reveal its answer early, yet every unfinished response can change the credit assigned to the others.

How much can we trust what is already written? Grading the first boxed answer and predicting zero in its absence agrees with 1,409 of 1,437 terminal rewards in our frozen audit (Figure~\ref{fig:prefix_example}b). Even a correct prediction leaves the policy score of the unwritten tokens unknown. We can use the prefix immediately if we also account for what remains hidden.

Both responses in Figure~\ref{fig:motivation}a have boxed an answer. \mname{PAIR} \citep{pair2026rollout} weights completed pairs by inverse joint probability. If each response continues independently with probability $1/2$, a pair receives weight four. Yet a single reward can multiply every observed prefix score. Such products need weight two.

\paragraph{RQ1. What must finish together?}
We split each policy score into prefix and suffix contributions and each reward into a prediction and a residual. Only a residual multiplied by another response's suffix score requires both completions (Section~\ref{sec:method}).

\paragraph{RQ2. When does finer selection help?}
A shared draw doubles the chance of observing both responses in the example at the same expected cost. We derive when prioritizing a subset removes enough error per token to beat that shared decision (Section~\ref{sec:theory}).

\paragraph{RQ3. Where should tokens go?}
Across 768 groups, changing budgets across prompts yields most of the observed reduction in gradient error. Only 94 groups receive multiple continuation rates. Replaying earlier cutoffs exposes a second tradeoff. Fewer responses have a boxed answer, and the prompt stratum helps predict success before a box appears (Section~\ref{sec:e4a}).

\begin{figure*}[!t]
  \centering
  \includegraphics[width=\textwidth]{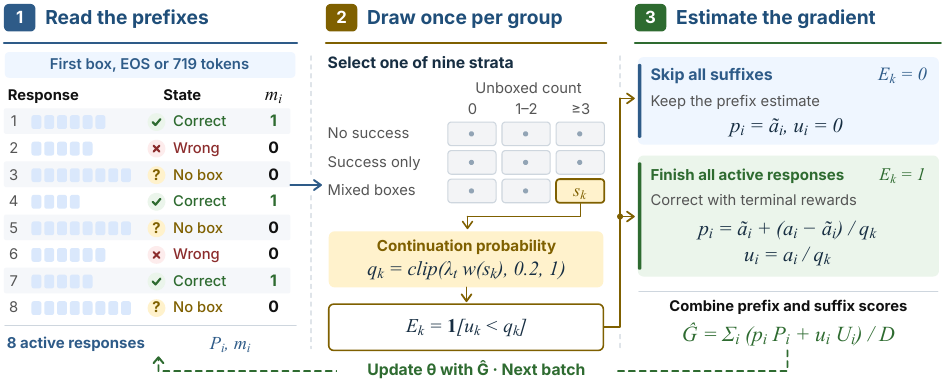}
  \caption{Whole9+box uses one draw per prompt. Three correct boxes, two wrong boxes and three unboxed responses select the bottom-right stratum. Both branches use all prefixes. A selected group also contributes the reward correction and suffix scores. The dashed arrow leads to the next batch.}
  \label{fig:method_overview}
\end{figure*}

We therefore test \mname{Whole9+box}, one draw per prompt with a first-box prior (Figure~\ref{fig:method_overview}). It leads on average at 25\% and 50\% of the online budget. The two complete seeds disagree at full budget (Section~\ref{sec:online_e4b}).

\section{Related Work}
\label{sec:related}

\paragraph{Group-relative gradients.}
GRPO \citep{shao2024deepseekmath}, RLOO \citep{ahmadian2024back} and related RLVR methods \citep{guo2025deepseekr1} use other responses as a reference. Clipping \citep{schulman2017proximal} and normalization \citep{liu2025understanding} can change the target. We compare estimators of one unclipped, group-centered gradient with a fixed denominator.

\paragraph{Selective observation.}
\mname{PAIR} \citep{pair2026rollout} weights each observed pair by the inverse of its inclusion probability \citep{horvitz1952generalization}. Active \citep{wang2026active} and semi-supervised $U$-statistics \citep{kim2024semisupervised} combine predicted and observed labels. Here, completing a response reveals both a reward and a vector of score contributions. We use the observed prefix as a control variate \citep{greensmith2004variance} and identify which products need each new observation.

\paragraph{Coordinating decisions.}
Coordinated sampling shares randomness across items \citep{cohen2013coordinated}. Randomized telescoping \citep{beatson2019efficient} and convex-hull allocation \citep{kahale2019optimal} exploit successive approximations to a target. Our approximations reveal successively larger subsets of a prompt's responses. Theorems~\ref{thm:unbiased}--\ref{thm:tiering} relate their costs to gradient error.

\section{RQ1. What Must Finish Together?}
\label{sec:method}

For a prompt $x$, sample $K$ responses $o_i$ from $\pi_\theta$. Each earns a terminal reward $y_i\in\{0,1\}$ and advantage $a_i=y_i-\bar y$, where bars denote group means. Split the policy score $S_i=\sum_{t=1}^{T_i}\nabla_\theta\log\pi_\theta(o_{i,t}\mid x,o_{i,<t})=P_i+U_i$ into the observed prefix score $P_i$ and the remaining suffix score $U_i$. A completed response has $U_i=0$.

The audit uses $K=8$ and a fixed denominator $D=B\cdot K\cdot1024=65536$ for batch size $B=8$. One prompt contributes
\begin{align}
  G &= \frac{1}{D}\!\sum_{i=1}^K (y_i - \bar{y}) S_i \nonumber\\
    &= \frac{1}{DK}\!\sum_{i<j}(y_i - y_j)(S_i - S_j).
\label{eq:target}
\end{align}
We condition on the full sampled responses when taking expectations. The decision to continue can use only what is visible at the cutoff.

\subsection{Three Levels of Observability}
Let $m_i\in[0,1]$ predict $y_i$ from the prefix. Our hard first-box prior sets $m_i=1$ for a correct first box and zero for an incorrect or missing box. Every prior uses $m_i=y_i$ once the response ends. Write $d_i=y_i-m_i$, $\bar d=K^{-1}\sum_j d_j$, $\tilde a_i=m_i-\bar m$ and $\bar P=K^{-1}\sum_i P_i$. Expanding Equation~\eqref{eq:target} gives
\begin{align}
 D G &= \underbrace{\sum_i \tilde a_i P_i}_{\text{no completion}}
 - \underbrace{\tfrac1K\sum_{i\ne j} d_j U_i}_{\text{two completions}} \nonumber\\
 &+ \underbrace{\sum_i\!\left[d_i(P_i-\bar P)
 + (\tilde a_i+\tfrac{K-1}{K}d_i)U_i\right]}_{\text{one completion per summand}} .
\label{eq:decomp}
\end{align}
Finishing response $i$ reveals its entire summand on the second line. Its residual corrects every prefix through $P_i-\bar P$. The factor $(K-1)/K$ accounts for its contribution to the mean. Only $d_jU_i$ with $j\ne i$ combines unknowns from two active responses.

\subsection{One Decision per Prompt}
Figure~\ref{fig:method_overview} illustrates a policy that never splits the active responses to a prompt. Compute the prefix estimate $G_0=D^{-1}\sum_i\tilde a_iP_i$. Choose $q>0$ from the prefixes and draw $E\sim\mathrm{Bernoulli}(q)$. If selected, finish all active responses and evaluate $G$. Otherwise keep $G_0$ alone. The estimator and its conditional error are
\begin{align}
  \widehat G &= G_0+\frac{E}{q}(G-G_0), \label{eq:control}\\
  \mathbb E\|\widehat G-G\|^2&=(q^{-1}-1)\|G-G_0\|^2. \label{eq:whole}
\end{align}
At $q=1/2$ the two possible estimates are $G_0$ and $2G-G_0$. Their mean is exactly $G$ even if the first answer is wrong. Equation~\eqref{eq:whole} explains why the size of the missing correction matters for allocation.

\subsection{Allowing Partial Groups}
Let $J_i$ indicate an observed outcome, $q_i=\Pr(J_i=1)>0$ and $\rho_{ij}=\Pr(J_iJ_j=1)>0$. Completed responses have $q_i=1$. Independent draws give $\rho_{ij}=q_iq_j$ for $i\ne j$. Sharing one $u\sim\mathrm{Uniform}[0,1)$ and setting $J_i=\mathbf{1}[u<q_i]$ gives $\rho_{ij}=\min(q_i,q_j)$ and at most $K+1$ nested masks. Figure~\ref{fig:motivation}b illustrates the weights.

Write $\widehat G=D^{-1}\sum_i(p_iP_i+u_iU_i)$. Table~\ref{tab:estimators} varies which terms use single-response weights. \mname{Edge} corrects predicted pairs. \mname{Pred} uses one completion for $\tilde a_iU_i$. \mname{Split} also weights residuals individually wherever Equation~\eqref{eq:decomp} permits. \mname{Prefix} and \mname{Suffix} isolate the changes to each score segment.

\begin{table}[t]
\tabsetup\checktable
\begin{tabular*}{\tablewidth}{@{\extracolsep{\fill}}lcc@{}}
\toprule
\thead{Estimator} & \thead{Prefix $p_i(J)$} & \thead{Active suffix $u_i(J)$} \\
\midrule
Edge   & $\tilde{a}_i + \Delta^{\mathrm{pair}}_i$ & $\frac{1}{K}\sum_j W_{ij}(y_i - y_j)$ \\
Pred   & $\tilde{a}_i + \Delta^{\mathrm{pair}}_i$ & $w_i \tilde{a}_i + \Delta^{\mathrm{pair}}_i$ \\
Suffix & $\tilde{a}_i + \Delta^{\mathrm{pair}}_i$ & $w_i(y_i - \bar{m}) - \frac{1}{K}\sum_j W_{ij} d_j$ \\
Prefix & $r_i - \bar{r}$ & $\frac{1}{K}\sum_j W_{ij}(y_i - y_j)$ \\
\oursrow
Split  & $r_i - \bar{r}$ & $w_i(y_i - \bar{m}) - \frac{1}{K}\sum_j W_{ij} d_j$ \\
\bottomrule
\end{tabular*}
\caption{Five estimators for the same mask $J$. Write $w_i=J_i/q_i$, $W_{ij}=J_iJ_j/\rho_{ij}$, $r_i=m_i+w_id_i$ and $\Delta_i^{\mathrm{pair}}=K^{-1}\sum_jW_{ij}(d_i-d_j)$. Finished responses have $q_i=1$, $m_i=y_i$ and $U_i=0$.}
\label{tab:estimators}
\end{table}

\paragraph{Allocating across and within prompts.}
We cross three group states (no known success, success without an incorrect box, success with an incorrect box) with the count of unboxed active responses ($0$, $1$--$2$, or $\ge3$). Within each of these nine strata, \mname{Whole9} assigns one rate proportional to the square root of the ratio of mean squared correction to mean suffix length (Equation~\eqref{eq:whole}). We clip rates to $[0.2,1]$ and calibrate on split $V$ to target half of the suffix tokens.

\mname{Nested9} can prioritize correct, incorrect or unboxed active responses within each stratum. On fit split $F$, it grows a subset by maximizing incremental error reduction per token. A single tier recovers \mname{Whole9}.

\section{RQ2. When Does Tiering Help?}
\label{sec:theory}
% ============================================================================
We compare conditional errors $M_s=\mathbb E_J\|\widehat G_s-G\|^2$ and ask when a subset merits its own rate. Appendix~\ref{app:proofs} gives the proofs.

\begin{theorem}[Conditional Unbiasedness]
\label{thm:unbiased}
For fixed full rollouts, a prefix-measurable prior $m$, and continuation probabilities satisfying $q_i > 0$, $\rho_{ij} > 0$, and $q_i=1, m_i=y_i$ for all terminated rollouts, all five estimators in Table~\ref{tab:estimators} (\mname{Edge}, \mname{Pred}, \mname{Suffix}, \mname{Prefix}, \mname{Split}) satisfy $\mathbb{E}_J[\widehat{G}_s(J)] = G$ under both independent and shared-threshold sampling.
\end{theorem}

\begin{proposition}[Exact Collapse Under Uniform Shared Sampling]
\label{prop:collapse}
Under shared-threshold sampling, if all active rollouts in group $k$ share a single continuation probability $q_i \equiv q_k \in (0,1]$ with group gate $E_k = \mathbf{1}[u_k < q_k]$, then all five estimators in Table~\ref{tab:estimators} coincide identically on every mask and reduce to
\begin{equation}
  p_i = \tilde{a}_i + \frac{E_k}{q_k}(a_i - \tilde{a}_i),
  \quad
  u_i = \frac{E_k}{q_k}\,a_i \;\; (\text{active } i).
\label{eq:collapse}
\end{equation}
\end{proposition}
These are exactly the prefix and suffix coefficients in Equation~\eqref{eq:control}. If only $i$ finishes, $d_iP_j$ is available while $d_iU_j$ remains hidden. Giving the first term its own weight changes its covariance with the second.

\begin{theorem}[Exact Shared-Sampling Risk Difference for Residual Splitting]
\label{thm:split}
Under shared-threshold sampling, order the distinct continuation probabilities as $1 = p_0 > p_1 > \dots > p_L > 0$, define nested level sets $A_t = \{i : q_i \ge p_t\}$ (so $A_0$ includes all certain completions), and set $\lambda_t = p_{t+1}^{-1} - p_t^{-1}$.
Let $G_t$ be the gradient using true rewards and full scores on $A_t$ and priors/prefixes outside $A_t$, $F_t = D(G - G_t)$, and $B_t = K^{-1}\sum_{i\in A_t, j\notin A_t} d_i (S_i - P_j)$. Then
\begin{equation}
  M_{\mathrm{Pred}} - M_{\mathrm{Split}}
  = \frac{1}{D^2}\!\sum_{t=0}^{L-1}\!\lambda_t\!(\|B_t\|^2+2\langle F_t,B_t\rangle).
\label{eq:thm2}
\end{equation}
\end{theorem}

\begin{remark}
The cross term can be negative enough for \mname{Split} to increase MSE. If the priors are exact on the tiers above the minimum rate, $B_t=0$ at every level and \mname{Pred} and \mname{Split} agree on every mask.
\end{remark}

\begin{theorem}[Necessary and Sufficient Criterion for Within-Group Tiering]
\label{thm:tiering}
For the nested \mname{Split} estimator in a stratum with full suffix cost $C_*$, expected budget $0<B<C_*$, unrestricted positive inclusion probabilities and baseline whole-group error $V_0 > 0$, a nested multi-tier allocation strictly reduces gradient MSE below uniform whole-group continuation if and only if there exists a non-trivial intermediate active subset $A$ ($0 < C(A) < C_*$) satisfying
\begin{equation}
  s(A) \;\triangleq\; \frac{V_0 - V(A)}{V_0} - \frac{C(A)}{C_*} \;>\; 0,
\label{eq:thm3}
\end{equation}
where $V(A)$ is the residual squared error after completing subset $A$ and $C(A)$ is its expected suffix length.
\end{theorem}

A subset costing a quarter of the suffix tokens must remove more than a quarter of the error. A binding probability floor can prevent the required change. Estimated suffix lengths can also place a subset on the wrong side of the boundary.

\begin{figure*}[!t]
  \centering
  \includegraphics[width=\textwidth]{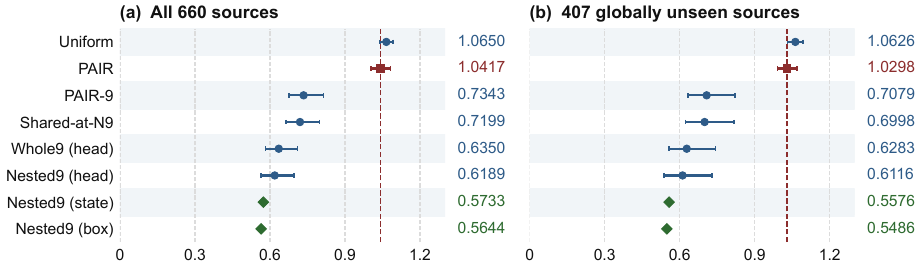}
  \caption{Normalized gradient MSE at comparable cost. The dashed lines mark PAIR. Whiskers give 95\% source-clustered intervals. State and box use fixed Nested9 probabilities and have point estimates only.}
  \label{fig:attribution}
\end{figure*}

\begin{table*}[!t]
\tabsetup\compacttable
\begin{tabular*}{\tablewidth}{@{\extracolsep{\fill}}clcccccc@{}}
\toprule
\multirow{2.4}{*}{\thead{Group}} & \multirow{2.4}{*}{\thead{Policy}}
& \multicolumn{3}{c}{\thead{All 660 sources (768 groups)}} & \multicolumn{3}{c}{\thead{407 globally unseen sources (498 groups)}} \\
\cmidrule(lr){3-5}\cmidrule(l){6-8}
& & \subhead{MSE$\downarrow$ [95\% CI]} & \subhead{Tokens} & \subhead{\% Full}
  & \subhead{MSE$\downarrow$ [95\% CI]} & \subhead{Tokens} & \subhead{\% Full} \\
\midrule
\refval{Target} & \refval{Full} & \refval{0.0000 [0.0000, 0.0000]} & \refval{378.68} & \refval{100.00\%} & \refval{0.0000 [0.0000, 0.0000]} & \refval{380.57} & \refval{100.00\%} \\
\midrule
 & Uniform & 1.0650 [1.0394, 1.0911] & 346.80 & 91.58\% & 1.0626 [1.0315, 1.0939] & 348.63 & 91.61\% \\
\multirow{-2}{*}{\thead{Base}} & PAIR~\tabcite{pair2026rollout} & 1.0417 [1.0047, 1.0813] & 346.11 & 91.40\% & 1.0298 [0.9915, 1.0695] & 348.17 & 91.49\% \\
\midrule
 & PAIR-shared & 0.9942 [0.9728, 1.0166] & 346.11 & 91.40\% & 0.9860 [0.9638, 1.0094] & 348.17 & 91.49\% \\
 & Nested-at-PAIR & 0.8165 [0.7830, 0.8491] & 346.11 & 91.40\% & 0.8154 [0.7766, 0.8538] & 348.17 & 91.49\% \\
 & PAIR-9 & 0.7343 [0.6753, 0.8144] & 345.75 & 91.31\% & 0.7079 [0.6327, 0.8224] & 347.65 & 91.35\% \\
 & PAIR-at-N9 & 0.7458 [0.6850, 0.8272] & 346.21 & 91.43\% & 0.7157 [0.6346, 0.8324] & 348.03 & 91.45\% \\
\multirow{-5}{*}{\thead{Controls}} & Shared-at-N9 & 0.7199 [0.6650, 0.7975] & 346.21 & 91.43\% & 0.6998 [0.6233, 0.8172] & 348.03 & 91.45\% \\
\midrule
 & \oursname{Whole9 (head)} & 0.6350 [0.5823, 0.7101] & 346.59 & 91.53\% & 0.6283 [0.5578, 0.7433] & 348.41 & 91.55\% \\
 & Whole-match (head) & 0.6214 [0.5668, 0.6978] & 347.00 & 91.64\% & 0.6194 [0.5458, 0.7357] & 348.81 & 91.65\% \\
\oursrow
\multirow{-3}{*}{\thead{Learned}} & \oursname{Nested9 (head)} & 0.6189 [0.5645, 0.6957] & 346.21 & 91.43\% & 0.6116 [0.5362, 0.7295] & 348.03 & 91.45\% \\
\midrule
 & \oursname{Nested9 (state)} & \second{0.5733} & 346.21 & 91.43\% & \second{0.5576} & 348.03 & 91.45\% \\
\oursrow
\multirow{-2}{*}{\thead{Priors}} & \oursname{Nested9 (box)} & \best{0.5644} & 346.21 & 91.43\% & \best{0.5486} & 348.03 & 91.45\% \\
\bottomrule
\end{tabular*}
\caption{Normalized gradient MSE and expected tokens per response. Full supplies the target. The last two rows vary the prior at fixed Nested9 probabilities after the 11 prespecified policies. \rankkey{} among selective policies. Cost spreads for PAIR, Whole9 and Nested9 are 0.127\% and 0.100\% of Full, both below the 1\% threshold.}
\label{tab:main_11}
\end{table*}

\section{RQ3. Where Should Tokens Go?}
\label{sec:e4a}
% ============================================================================

\subsection{Frozen Gradient Audit}
We use three \mname{Qwen2.5-Math-1.5B} \citep{yang2024qwen25math} checkpoints after 150 forward-KL distillation updates (seeds 42--44) on problems derived from \mname{MATH} \citep{hendrycks2021measuring}. We pause at $\tau_c$, the earliest of the first complete nonempty \verb|\boxed{}| answer, token $c$, natural termination or the context limit. The primary audit uses $c=719$. A single frozen grader scores boxes and final answers.

For each seed, we reserve 256 of 800 prompts for auxiliary heads ($H$), 160 to fit allocation rules ($F$), 64 to calibrate cost ($V$), 64 for development ($P$) and 256 for testing ($T$). The pooled test set contains 6,144 responses in 768 groups from 660 sources. Each source was unseen in the corresponding seed's training prefix, but 253 appeared in another seed's prefix. Before unblinding, we therefore also specified a subset of 498 groups (3,984 responses) from 407 globally unseen sources.

We fixed the protocol and allocation rules before a separate process scored the held-out set $T$ once. Every policy chooses from prefixes alone. The scorer uses the same complete responses for every policy. We use exact Gram matrices to sum over at most 256 independent or nine shared masks per group (Appendix~\ref{app:tables}). All three gradient checks passed and the original checkpoints remained unchanged.

We divide total squared error by full-gradient energy, $R_s=\sum_k M_{ks}/\sum_k\|G_k\|^2$. An all-wrong group has zero energy but can still contribute error. For baseline $b$, the primary reduction is $G_b=100(1-R_{\mathrm{Nested9}}/R_b)$. Audit intervals use 20,000 paired bootstrap resamples clustered by source.

\begin{table*}[t]
\tabsetup\densetable
\begin{tabular*}{\tablewidth}{@{\extracolsep{\fill}}cccccccc@{}}
\toprule
\multirow{2.4}{*}{\thead{Sources}} & \multirow{2.4}{*}{\thead{Seed}}
& \multicolumn{2}{c}{\thead{Audit coverage}} & \multicolumn{2}{c}{\thead{Primary reductions (97.5\% CI)}} & \multicolumn{2}{c}{\thead{Matched cost (95\% CI)}} \\
\cmidrule(lr){3-4}\cmidrule(lr){5-6}\cmidrule(l){7-8}
& & \subhead{Groups / src.} & \subhead{Spread} & \subhead{vs.\ PAIR} & \subhead{vs.\ Whole9} & \subhead{vs.\ Whole-match} & \subhead{Oracle} \\
\midrule
\summaryrow
 & Pooled & 768 / 660 & 0.127\% & 40.59\% [31.57, 46.71] & 2.54\% [-1.24, 6.30] & 0.41\% [-3.75, 4.72] & 4.25\% [1.46, 7.76] \\
 & 42 & 256 / 256 & 0.116\% & 46.18\% [23.07, 58.46] & 1.46\% [-7.05, 9.38] & -4.54\% [-14.08, 3.33] & 7.22\% [-0.11, 16.98] \\
 & 43$^\star$ & 256 / 256 & 0.455\% & 39.64\% [30.40, 47.20] & 0.00\% [0.00, 0.00] & 0.00\% [0.00, 0.00] & 0.00\% [0.00, 0.00] \\
\multirow{-4}{*}{\thead{660}} & 44 & 256 / 256 & 0.199\% & 35.91\% [28.20, 42.75] & 4.75\% [-1.32, 11.34] & 4.21\% [-2.42, 11.84] & 4.19\% [2.06, 6.96] \\
\midrule
\summaryrow
 & Pooled & 498 / 407 & 0.100\% & 40.61\% [26.86, 48.69] & 2.66\% [-2.65, 8.06] & 1.26\% [-4.66, 7.49] & 5.51\% [1.57, 10.87] \\
 & 42 & 170 / 170 & 0.432\% & 41.41\% [8.58, 58.31] & 2.02\% [-8.60, 11.72] & -1.93\% [-13.60, 7.30] & 8.66\% [-0.44, 21.42] \\
 & 43$^\star$ & 162 / 162 & 0.369\% & 40.87\% [30.40, 49.08] & 0.00\% [0.00, 0.00] & 0.00\% [0.00, 0.00] & 0.00\% [0.00, 0.00] \\
\multirow{-4}{*}{\thead{407}} & 44 & 166 / 166 & 0.309\% & 39.76\% [31.17, 46.86] & 4.34\% [-4.16, 13.18] & 4.50\% [-5.38, 15.10] & 4.83\% [1.94, 8.85] \\
\bottomrule
\end{tabular*}
\caption{How much does Nested9 gain over each baseline? Spread is the expected cost range relative to Full. $^\star$Seed~43 has no qualifying subset on $F$, so Nested9 equals Whole9. The oracle matches realized suffix costs after unblinding. Table~\ref{tab:app_loso} gives sensitivity checks.}
\label{tab:primary_seeds}
\end{table*}

\begin{figure*}[!t]
  \centering
  \includegraphics[width=\textwidth]{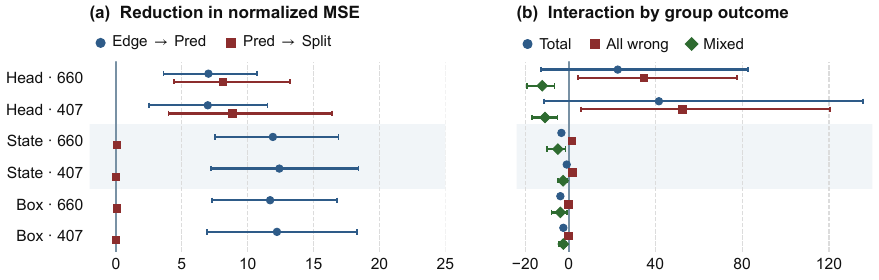}
  \caption{How the prior changes estimator error. Each row names a prior and source count. Both panels show normalized MSE differences in units of $10^{-3}$. Whiskers show the bootstrap intervals reported in Tables~\ref{tab:priors} and~\ref{tab:interaction}.}
  \label{fig:diagnostics}
\end{figure*}

\subsection{Across Prompts or Within Groups?}

\mname{PAIR} assigns probabilities to individual responses using predicted rewards and lengths. We vary the budget per prompt, then ask what a common draw and prefix information add at fixed probabilities.

\paragraph{Across prompts.}
Table~\ref{tab:main_11} and Figure~\ref{fig:attribution} separate budget allocation from estimation. Retaining independent pairwise weighting and reallocating tokens across nine prompt strata (\mname{PAIR-9}) reduces MSE by 29.50\% relative to \mname{PAIR}. With a learned prior and one shared decision per prompt, \mname{Whole9} reduces MSE by 39.04\% on all sources and 38.99\% on globally unseen sources.

\begin{figure*}[t]
  \centering
  \includegraphics[width=\textwidth]{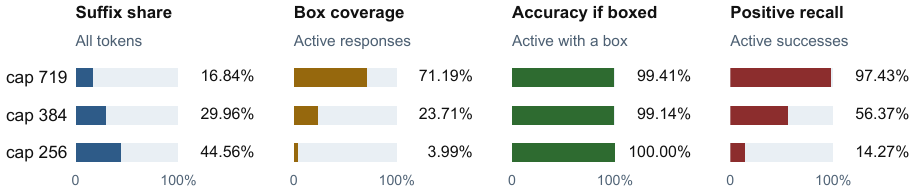}
  \caption{Earlier cutoffs leave more tokens to save and fewer boxes to grade. All caps use the same 6,144 responses. Recall is the fraction of eventually correct active responses already predicted correct.}
  \label{fig:cutoffs}
\end{figure*}

\paragraph{Within prompts.}
With the same learned prior, \mname{Nested9} reduces MSE relative to \mname{PAIR} by 40.59\% (97.5\% CI $[31.57,46.71]$) and 40.61\% ($[26.86,48.69]$), respectively. The additional reduction relative to \mname{Whole9} is 2.54\% ($[-1.24,6.30]$) and 2.66\% ($[-2.65,8.06]$). Both intervals include zero and the prespecified 5\% threshold. The audit establishes neither superiority at that threshold nor equivalence.

\paragraph{Holding probabilities fixed.}
At \mname{Nested9} probabilities, sharing the random draw reduces MSE by 3.47\% relative to independent pairwise sampling. Using prefix information then reduces it by 14.04\% relative to shared pairwise weighting (17.87\% at \mname{PAIR} probabilities). These contrasts use different denominators and cannot be added.

\subsection{How Often Does Tiering Help?}

Only 94 of 768 groups (12.2\%) receive multiple rates, including 63 of 498 on the unseen subset. In 219 groups all responses have ended. Another 455 receive one active rate. On seed~43 no subset passes the criterion on $F$, so \mname{Nested9} coincides with \mname{Whole9}. Of seven selected subsets in the other seeds, six retain a positive score on all test sources and five on unseen sources (Table~\ref{tab:app_thm3}).

The comparison depends on how well we know the cost of a suffix (Table~\ref{tab:primary_seeds}). A post-hoc oracle matching realized cost per prompt gives tiering a 4.25\% gain on all sources and 5.51\% on unseen sources. Matching predicted cost gives 0.41\% and 1.26\%, with both intervals spanning zero. With predicted costs \mname{Nested9} spends 0.790 fewer tokens per response on all sources (95\% CI $[-1.251,-0.362]$ for the signed difference).

\subsection{What the First Box Reveals}

We hold the \mname{Nested9} probabilities fixed and replace the neural prior (\texttt{head}) with either a mean reward per prefix state on $F$ (\texttt{state}) or the binary rule (\texttt{box}). The hard rule makes 28 errors among 1,437 active responses (1.95\%). Six of 839 correct boxes later fail, none of 184 incorrect boxes later succeed, and 22 of 414 unboxed responses eventually succeed. On unseen sources, 13 of 948 predictions are wrong (1.37\%, Table~\ref{tab:app_trans}).

With \texttt{box}, MSE falls from 0.6189 to 0.5644, an 8.80\% reduction from \texttt{head} and 45.82\% from \mname{PAIR} (46.73\% on unseen sources). Even a perfect reward prediction leaves $\tilde a_iU_i$ unknown. Giving this product a single-response weight (\mname{Edge} to \mname{Pred}) reduces risk by 2.031\% on all sources and 2.180\% on unseen sources. Further splitting residuals gives identical estimates on every mask in 767/768 and 498/498 groups, respectively (Figure~\ref{fig:diagnostics}a, Table~\ref{tab:priors}).

\subsection{The Role of All-Zero Groups}
With learned heads, the estimated interaction of shared draws and residual splitting is $+0.02264$ (98.75\% CI $[-0.01278,0.08281]$). Its sign depends on the group. The 447 all-wrong groups contribute $+0.03479$, while 320 mixed groups contribute $-0.01216$ (Figure~\ref{fig:diagnostics}b, Table~\ref{tab:interaction}). Under the first-box rule, the all-wrong contribution is zero in this audit. A lower aggregate error can thus reflect less noise on groups whose full gradient vanishes.

\subsection{What Changes at an Earlier Cutoff?}
\label{sec:cutoff}
We replay the same responses with caps of 384 and 256 tokens (Figure~\ref{fig:cutoffs}). The share of tokens after the cutoff rises from 16.84\% to 29.96\% and 44.56\%. Uniformly continuing half the active responses would save 8.42\%, 14.98\% and 22.28\% of total generation in expectation.

\paragraph{A missing box is ambiguous.}
When a box is visible, its grade agrees with the terminal reward at least 99\% of the time at every cap. But the fraction of active responses with a box falls from 71.19\% to 23.71\% and then 3.99\%. At 384 tokens, the hard rule still predicts 84.55\% of rewards correctly, yet it recognizes just 56.37\% of eventual successes. False negatives account for 373 of 378 errors at 384 and all 733 errors at 256 (Appendix~\ref{app:cutoff}).

\paragraph{Estimating rewards before a box appears.}
At $\tau_{384}$, 1,866 of 2,446 active responses have no box. We retain visible box grades. For unboxed responses, we replace zero by the success rate of unboxed active responses on the same seed's fit split $F$. We compare a single mean with a separate mean for each of the nine prompt strata. Neither requires training a prediction head.

\begin{table}[!ht]
\tabsetup\compacttable
\begin{tabular*}{\tablewidth}{@{\extracolsep{\fill}}lccc@{}}
\toprule
\multirow{2.4}{*}{\thead{Unboxed prior}} & \multicolumn{2}{c}{\thead{Active responses}} & \thead{Group of eight} \\
\cmidrule(lr){2-3}\cmidrule(l){4-4}
& \subhead{Brier$\downarrow$} & \subhead{Variance$\downarrow$} & \subhead{Centered var.$\downarrow$} \\
\midrule
Zero & 0.154538 & 0.131903 & 0.041992 \\
Global mean & \second{0.131182} & \second{0.129840} & \second{0.038131} \\
\oursrow
\oursname{Stratum mean} & \best{0.122492} & \best{0.121631} & \best{0.036442} \\
\bottomrule
\end{tabular*}
\caption{Reward prediction at the 384-token cap. Only the prediction for unboxed active responses varies. We rank each column by its point estimates.}
\label{tab:hybrid}
\end{table}

\begin{table*}[!t]
\tabsetup\compacttable
\begin{tabular*}{\tablewidth}{@{\extracolsep{\fill}}clccccccc@{}}
\toprule
\multirow{2.4}{*}{\thead{Metric}} & \multirow{2.4}{*}{\thead{Policy or contrast}}
& \multicolumn{2}{c}{\thead{Mean, seeds 42--44}}
& \multicolumn{3}{c}{\thead{Full budget by seed}}
& \multicolumn{2}{c}{\thead{Full budget, seeds 42 and 43}} \\
\cmidrule(lr){3-4}\cmidrule(lr){5-7}\cmidrule(l){8-9}
& & \subhead{25\%$\uparrow$} & \subhead{50\%$\uparrow$} & \subhead{42$\uparrow$} & \subhead{43$^\dagger\uparrow$} & \subhead{44$^\dagger$} & \subhead{Mean$\uparrow$} & \subhead{97.5\% CI} \\
\midrule
& Full & \second{44.698} & \second{46.895} & \second{49.695} & \best{57.471} & 48.511 & \best{53.583} & --- \\
& PAIR~\tabcite{pair2026rollout} & 39.827 & 30.627 & 47.266 & \second{52.625} & 0.000 & 49.945 & --- \\
\oursrow
\multirow{-3}{*}{\thead{Avg@16} (\%)} & \oursname{Whole9+box} & \best{45.776} & \best{51.847} & \best{55.176} & 51.746 & \drop{Stopped} & \second{53.461} & --- \\
\midrule
\multirow{2}{*}{\thead{$\Delta$ (pp)}} & vs.\ PAIR & $+5.949$ & $+21.220$ & $+7.910$ & $-0.879$ & --- & $+3.516$ & $[+2.618,+4.437]$ \\
& vs.\ Full & $+1.078$ & $+4.952$ & $+5.481$ & $-5.725$ & --- & $-0.122$ & $[-0.989,+0.732]$ \\
\bottomrule
\end{tabular*}
\caption{Avg@16 by token budget. $\Delta$ is Whole9+box minus the baseline. $^\dagger$\,Supplementary endpoints. Whole9+box stopped at 73.568\% on seed~44. PAIR's zero is observed. \best{Bold} and \second{underline} mark first and second in complete columns. Intervals use seeds 42 and 43 only. We round scores and means separately.}
\label{tab:e4b_online}
\end{table*}

\begin{algorithm*}[!t]
\caption{Whole9+box for group-relative policy updates}
\label{alg:whole9box}
\footnotesize
\setlength{\fboxsep}{2.4pt}
\algkw{Input} Policy $\pi_\theta$, stratum weights $w(s)$, initial $\lambda_1$, suffix target $\beta=0.50$, floor $q_{\min}=0.20$ and rate $\eta=0.10$.\\
\algkw{Output} A policy update at step $t$ if safeguards permit, and a multiplier for the next step.\\[-1pt]
{\color{algrule}\hrule height .4pt}\vspace{3pt}
\begin{minipage}[t]{.488\linewidth}
\algstagehdr{1\quad Predict rewards and select groups}
\algline{1}{\algkw{For each} prompt $x_k$, sample $K=8$ prefixes. Stop at the first complete nonempty box, token 719 or the end.}
\algline{2}{Set $m_{k,i}$ to $y_{k,i}$ if finished, 1 for a correct first box on an active response, and 0 otherwise.}
\algline{3}{Assign stratum $s_k$ from the prefixes.\algcm{Nine strata}}
\algline{4}{Set $q_k=\mathrm{clip}(\lambda_t w(s_k),q_{\min},1)$, or $q_k=1$ if all responses have finished.}
\algline{5}{Draw $u_k\sim\mathrm{Uniform}[0,1)$ once. Set $E_k=\mathbf{1}[u_k<q_k]$.}
\algline{6}{\algkw{If} $E_k=1$, resume all active responses from their exact token IDs and grade their final rewards.}
\end{minipage}\hfill
{\color{algrule}\vrule width .6pt}\hfill
\begin{minipage}[t]{.488\linewidth}
\algstagehdr{2\quad Correct the estimate and update the policy}
\algline{7}{Start with $A^{\rm pre}_{k,i}=m_{k,i}-\bar m_k$ and $A^{\rm suf}_{k,i}=0$.}
\algline{8}{\algkw{If} $E_k=1$, set $a_{k,i}=y_{k,i}-\bar y_k$. For every response, add $(a_{k,i}-A^{\rm pre}_{k,i})/q_k$ to $A^{\rm pre}_{k,i}$. On active responses set $A^{\rm suf}_{k,i}=a_{k,i}/q_k$.}
\algline{9}{Apply the gradient safeguards before a descent step on the loss over observed tokens,}
\centering
$\displaystyle -\frac{1}{D}\!\sum_{k,i}\!\left(A^{\rm pre}_{k,i}\log\pi_\theta(\mathrm{pre}_{k,i})+A^{\rm suf}_{k,i}\log\pi_\theta(\mathrm{suf}_{k,i})\right).$\par
\raggedright
\algline{10}{Estimate the exponential moving average of the suffix ratio $\hat\beta_t$ from completed steps with inverse weights $1/q_k$. Set $\lambda_{t+1}=\lambda_t\exp(\eta(\beta-\hat\beta_t))$.}
\end{minipage}
\end{algorithm*}

Relative to zero, the stratum mean reduces active Brier score by 20.74\%, active residual variance by 7.79\% and group-centered residual variance by 13.22\% (Table~\ref{tab:hybrid}). Even against a global mean, the reductions are 6.62\%, 6.32\% and 4.43\%. All six pooled 95\% intervals exclude zero (Appendix~\ref{app:hybrid}).

Centering matters because the advantage error is $a_i-\tilde a_i=d_i-\bar d$. The full correction also depends on the score vectors,
\begin{equation}
 D(G-G_0)=\sum_i\big[(d_i-\bar d)P_i+a_iU_i\big].
\label{eq:correction}
\end{equation}
The replay measures the scalar coefficients of $P_i$. Their variance alone cannot determine the squared norm in Equation~\eqref{eq:whole}.

\section{Online Training by Token Budget}
\label{sec:online_e4b}
% ============================================================================

Online we combine \mname{Whole9}'s shared draw with the hard first-box rule at $\tau_{719}$ (Algorithm~\ref{alg:whole9box}). Training tests the combined policy. Its frozen MSE is unknown (Table~\ref{tab:crossed}). The 45.82\% reduction used \mname{Nested9} probabilities.

A finished response can still need correction. If one of eight rewards rises by one, the other advantages fall by $1/8$. Proposition~\ref{prop:collapse} scales this change by $1/q_k$ on selection, even for $m_i=y_i$ and $U_i=0$.

\subsection{Learning at a Fixed Token Budget}
For each seed (42--44), all policies start at step~150. The budget counts tokens generated by \mname{Full}. Both selective policies use $\tau_{719}$ and adapt to past costs. \mname{PAIR} uses frozen heads and independent draws. Algorithm~\ref{alg:whole9box} targets half of suffix tokens. We measure Avg@16, the mean fraction correct among 16 samples per held-out problem.

Overspending lowers $\lambda$. The floor caps group weights at five without bounding gradient norms.

\mname{Whole9+box} has the highest three-seed mean at 25\% and 50\% of the budget (Table~\ref{tab:e4b_online}). Its lead over \mname{Full} grows from 1.078 to 4.952 percentage points (pp). Over the same interval, \mname{PAIR} falls by 9.200~pp.

\subsection{Does the Lead Last?}
At full budget, \mname{Whole9+box} ranks first on seed~42 and last on seed~43. On seed~44 it stops at 73.568\%, while \mname{PAIR} scores zero. The missing endpoint prevents both three-seed tests, superiority over \mname{PAIR} and noninferiority to \mname{Full} (Appendix~\ref{app:online}). The endpoint mean excludes seed~44, so it cannot be compared directly with earlier means.

Against \mname{PAIR}, the differences are $+7.910$ and $-0.879$~pp. The mean of $+3.516$~pp (97.5\% CI $[+2.618,+4.437]$) describes these two seeds only. Its interval does not capture the reversal across runs.

Against \mname{Full}, the mean is $-0.122$~pp across seeds ($+5.481$ and $-5.725$). The lower end of the 97.5\% interval is $-0.989$~pp, below the $-0.50$~pp noninferiority margin.

\paragraph{Why did seed 44 stop?}
Three consecutive pre-clipping norms above 20 stopped training before update~284. Entropy stayed above threshold. Box errors rose from 5.28\% over the preceding 131 updates to 20.59\% (14/68) over the last two. The logged norm covers the full gradient. Equation~\eqref{eq:whole} concerns only the correction. These observations cannot identify the cause of the spike (Appendix~\ref{app:trip}).

\section{Conclusion}
\label{sec:conclusion}

A prefix lets us estimate a group update before every answer is known. Allocating tokens across prompts reduced gradient error. Finer selection within prompts gave uncertain gains. Online, one draw per prompt with a first-box prior improved early mean accuracy, but its full-budget advantage remains unresolved. Earlier cutoffs leave more tokens to save. Predicting rewards before a box appears helps in replay. Its effect on gradient error remains open.

\clearpage
\section*{Limitations}
\label{sec:limitations}

We study three checkpoints of one model with one math grader. Equivalence to the historical training verifier remains unverified. The grader logged occasional comparison timeouts and parsing warnings. We made no manual changes to scores. Of 660 sources unseen by their corresponding seed, 253 occurred in another seed's training prefix. The 407-source subset shares observations with the full audit.

Our unbiasedness result assumes positive inclusion probabilities and a fixed denominator. It does not extend to clipping, stochastic normalization or the trajectory of optimizer updates. Frozen gradient comparisons use $\tau_{719}$, $K=8$, a 50\% suffix target and a 0.20 floor. The roughly 8.6\% reduction in expected total generation at this operating point differs from the 8.42\% uniform calculation in Appendix~\ref{app:cutoff}. Neither includes calibration, scheduling or backward-pass costs.

The exploratory cutoff and prior comparisons reuse the same test responses. They measure token counts and scalar residuals. They cannot establish a reduction in gradient variance, improved training stability or faster execution. At full budget, restricting the comparison to complete seeds excludes both the interrupted run and the observed zero. The intervals cannot establish stability across new training seeds.

\section*{Ethical Considerations}
This work investigates mathematical reasoning optimization and variance reduction for open-weight language models using public mathematical benchmarks. No personal, sensitive, or human-subject data is involved. The frozen audit used a prespecified protocol, separate design and scoring processes, and a single unblinding. We label supplementary endpoints and report the interrupted run alongside the observed scores.

\bibliography{references}

% ============================================================================
% APPENDIX
% ============================================================================
\appendix

\section{Complete Mathematical Proofs}
\label{app:proofs}

\subsection{Proof of Theorem~\ref{thm:unbiased}}
\begin{proof}
Fix the prompt, prefix trajectories, frozen prior $m$, and continuation probabilities $q_i > 0$, $\rho_{ij} > 0$ (with $q_i = 1, m_i = y_i, U_i = 0$ for all terminated rollouts).
Let $w_i = J_i / q_i$ and $W_{ij} = J_i J_j / \rho_{ij}$.
By definition of marginal and joint inclusion probabilities, $\mathbb{E}[w_i] = \Pr(J_i=1)/q_i = 1$ and $\mathbb{E}[W_{ij}] = \Pr(J_i J_j = 1)/\rho_{ij} = 1$ for all $i,j \in \{1,\dots,K\}$ under both independent and shared-threshold sampling (note $\rho_{ii} = q_i$, so $W_{ii} = w_i$).

For every response, linearity gives
\[
 \mathbb E[\Delta_i^{\mathrm{pair}}]=d_i-\bar d,\qquad
 \mathbb E[r_i-\bar r]=y_i-\bar y.
\]
Adding $\tilde a_i$ to the first expectation yields $a_i$, proving the prefix claim for both forms in Table~\ref{tab:estimators}. For active suffixes, the three forms satisfy
\begin{align*}
 \mathbb E\big[\tfrac1K\textstyle\sum_j W_{ij}(y_i-y_j)\big]&=y_i-\bar y,\\
 \mathbb E[w_i\tilde a_i+\Delta_i^{\mathrm{pair}}]&=\tilde a_i+d_i-\bar d,\\
 \mathbb E\big[w_i(y_i-\bar m)-\tfrac1K\textstyle\sum_j W_{ij}d_j\big]&=y_i-\bar m-\bar d.
\end{align*}
Each right-hand side equals $a_i$. For terminated responses the suffix score vanishes.
Because $P_i$ and $U_i$ are fixed conditioned on the realized full rollouts, $\mathbb{E}_J[\widehat{G}_s(J)] = D^{-1}\sum_i (\mathbb{E}[p_i]P_i + \mathbb{E}[u_i]U_i) = G$.
\end{proof}

\subsection{Proof of Proposition~\ref{prop:collapse}}
\begin{proof}
Let $\mathcal{A}$ be the set of active rollouts and $\mathcal{T} = \{1,\dots,K\}\setminus \mathcal{A}$ the terminated rollouts.
Under shared-threshold sampling with $q_i \equiv q_k$ for all $i \in \mathcal{A}$ and $q_j = 1$ for all $j \in \mathcal{T}$, every active rollout shares the same indicator $J_i = E_k = \mathbf{1}[u_k < q_k]$, while $J_j = 1$ and $d_j = y_j - m_j = 0$ for all $j \in \mathcal{T}$.
Hence:
(i) for $i \in \mathcal{A}$ and any $j \in \{1,\dots,K\}$, $\rho_{ij} = \min(q_i, q_j) = q_k$ and $J_i J_j = E_k$, so $W_{ij} = E_k/q_k = w_i$;
(ii) for $i \in \mathcal{T}$ and $j \in \mathcal{A}$, $W_{ij} = E_k/q_k$;
(iii) for $i, j \in \mathcal{T}$, $d_i = d_j = 0$.

Substituting into Table~\ref{tab:estimators}:
For any $i$ (active or terminated), $r_i - \bar{r} = \tilde{a}_i + \frac{E_k}{q_k}(d_i - \bar{d})$ because $d_j = 0$ on $\mathcal{T}$ and $w_j = E_k/q_k$ on $\mathcal{A}$.
Similarly, $\Delta^{\mathrm{pair}}_i = \frac{1}{K}\sum_{j} W_{ij}(d_i - d_j) = \frac{E_k}{q_k}(d_i - \bar{d})$ (noting for $i\in\mathcal{T}$, $d_i=0$ and $W_{ij}d_j = \frac{E_k}{q_k}d_j$ for $j\in\mathcal{A}$ and $0$ for $j\in\mathcal{T}$).
Thus every prefix estimator equals $\tilde{a}_i + \frac{E_k}{q_k}(d_i - \bar{d}) = \tilde{a}_i + \frac{E_k}{q_k}(a_i - \tilde{a}_i)$.
For any active suffix $i \in \mathcal{A}$, since $W_{ij} = w_i = E_k/q_k$ for all $j$, we obtain:
\begin{align*}
  u_i^{\mathrm{Edge}} &= \frac{E_k}{q_k}\cdot\frac{1}{K}\sum_j(y_i - y_j) = \frac{E_k}{q_k}a_i,\\
  u_i^{\mathrm{Pred}} &= \frac{E_k}{q_k}\big(\tilde{a}_i + d_i - \bar{d}\big) = \frac{E_k}{q_k}a_i,\\
  u_i^{\mathrm{Split}} &= \frac{E_k}{q_k}\big(y_i - \bar{m} - \bar{d}\big) = \frac{E_k}{q_k}a_i.
\end{align*}
All five estimators coincide identically on both masks $E_k \in \{0,1\}$.
\end{proof}

\subsection{Proof of Theorem~\ref{thm:split}}
\begin{proof}
Under shared-threshold sampling with distinct levels $1 = p_0 > p_1 > \dots > p_L > 0$ (and $p_{L+1} = 0$), partition $[0,1)$ into intervals $I_r = [p_{r+1}, p_r)$ of probability mass $\mu_r = p_r - p_{r+1}$ for $r = 0, \dots, L$.
When $u \in I_r$, the observed set of completed rollouts is exactly $A_r = \{i : q_i \ge p_r\}$.
Define the nested indicator $\chi_t(u) = \mathbf{1}[u < p_t] = \mathbf{1}[A_t \subseteq A_r]$ with $\mathbb{E}[\chi_t] = p_t$, and the zero-mean martingale difference variables
\[
  \xi_t(u) \;\triangleq\; \frac{\chi_{t+1}(u)}{p_{t+1}} - \frac{\chi_t(u)}{p_t}, \qquad t = 0, \dots, L-1.
\]
Direct calculation shows $\mathbb{E}[\xi_t] = 0$, $\mathbb{E}[\xi_t^2] = p_{t+1}^{-1} - p_t^{-1} = \lambda_t$, and for $s < t$,
\[
  \mathbb{E}[\xi_s \xi_t] = \mathbb{E}\!\left[\xi_s \, \mathbb{E}[\xi_t \mid \chi_{s+1}]\right] = 0,
\]
because $\chi_t$ and $\chi_{t+1}$ both vanish when $\chi_{s+1}=0$ and have conditional expectation $p_t/p_{s+1}$ and $p_{t+1}/p_{s+1}$ when $\chi_{s+1}=1$. Thus $\{\xi_t\}_{t=0}^{L-1}$ are mutually orthogonal in $L^2$.

Expressing $w_i = 1 + \sum_{t: i\notin A_t} \xi_t$ (since $q_i = p_{\tau(i)}$ implies $\frac{\chi_{\tau(i)}}{p_{\tau(i)}} - 1 = \sum_{t=0}^{\tau(i)-1}\xi_t$) and $W_{ij} = \frac{\chi_{\max(\tau(i),\tau(j))}}{p_{\max(\tau(i),\tau(j))}} = 1 + \sum_{t: \{i,j\}\not\subseteq A_t}\xi_t$, substituting into the \mname{Split} and \mname{Pred} definitions gives exact orthogonal expansions of their errors:
\begin{align*}
  D\big(\widehat{G}_{\mathrm{Split}} - G\big) &= \sum_{t=0}^{L-1} \xi_t F_t, \\
  D\big(\widehat{G}_{\mathrm{Pred}} - \widehat{G}_{\mathrm{Split}}\big) &= \sum_{t=0}^{L-1} \xi_t B_t,
\end{align*}
where $F_t = D(G - G_t)$ collects all terms unobserved when only $A_t$ is complete, and $B_t = K^{-1}\sum_{i\in A_t, j\notin A_t} d_i (S_i - P_j)$ collects the exact discrepancy between pairwise weighting $W_{ij}$ (which stays unactivated when $i\in A_t, j\notin A_t$) and single-rollout weighting $w_i$ (which activates on $A_t$).
Therefore $D(\widehat{G}_{\mathrm{Pred}} - G) = \sum_{t=0}^{L-1} \xi_t (F_t + B_t)$.
Taking squared $L^2$ norms and invoking orthogonality $\mathbb{E}[\xi_s \xi_t] = \lambda_t \delta_{st}$ gives:
\begin{align*}
  &D^2(M_{\mathrm{Pred}} - M_{\mathrm{Split}})\\
  &=\!\sum_{t=0}^{L-1}\!\lambda_t\big(\|F_t + B_t\|^2 - \|F_t\|^2\big) \\
  &=\sum_{t=0}^{L-1}\!\lambda_t\big(\|B_t\|^2 + 2\langle F_t, B_t\rangle\big),
\end{align*}
completing the proof.
\end{proof}

\noindent\textbf{Illustrative sign reversal with fixed rewards.}
To see concretely why disagreement energy $\|B_t\|^2$ need not yield positive risk reduction, consider two scalar suffix gradients $U_1=1$ and $U_2=a$ with zero prefix gradients and zero priors ($m_1=m_2=0$), binary rewards $(1,0)$, and continuation probabilities $(1,1/2)$.
With $J$ indicating completion of the second rollout, the normalized target (for $D=1$) and estimators are
\[
  G = \tfrac{1-a}{2}, \;
  \widehat{G}_{\mathrm{Pred}} = J(1-a), \quad
  \widehat{G}_{\mathrm{Split}} = \tfrac{1}{2} - Ja.
\]
The expected squared disagreement $\mathbb{E}[(\widehat{G}_{\mathrm{Split}} - \widehat{G}_{\mathrm{Pred}})^2] = 1/4$ is independent of $a$, whereas the risk difference is $M_{\mathrm{Pred}} - M_{\mathrm{Split}} = (1-2a)/4$. Changing $a$ from $1/4$ to $3/4$ reverses the sign from $+1/8$ to $-1/8$ without altering any reward, prior, or selection probability.

\subsection{Proof of Theorem~\ref{thm:tiering}}
\begin{proof}
Fix a stratum with total active suffix cost $C_* > 0$ and baseline whole-group error $V_0 > 0$, where completing no active rollouts ($A_0=\varnothing$) leaves squared error $V(\varnothing) = V_0$ at cost $C(\varnothing)=0$, while completing all active rollouts ($A_*$) leaves $V(A_*)=0$ at cost $C(A_*)=C_*$.
For any shared-threshold nested chain $\varnothing = A_0 \subset A_1 \subset \dots \subset A_m = A_*$ with strictly decreasing tier probabilities $1 \ge p_1 > p_2 > \dots > p_m > 0$ satisfying the fixed expected suffix budget
\[
  \sum_{t=1}^{m} p_t \big(C(A_t) - C(A_{t-1})\big) = B \in (0, C_*),
\]
the expected error of the nested estimator (by the same orthogonal increment decomposition as Theorem~\ref{thm:split}, with $\Delta V_t = V(A_{t-1}) - V(A_t)$ and $\Delta C_t = C(A_t) - C(A_{t-1}) > 0$) is
\[
  \mathcal{R}(\{A_t, p_t\}) = \sum_{t=1}^{m} \left(\frac{1}{p_t} - 1\right)\Delta V_t.
\]
For uniform whole-group continuation ($m=1, A_1 = A_*, p_1 = B/C_*$), the risk is $\mathcal{R}_{\mathrm{whole}} = (C_*/B - 1)V_0$.
The increments $\Delta V_t$ may have either sign. The argument below uses their partial sums.

\textbf{Sufficiency ($\Leftarrow$):} Suppose $\exists A$ with $0 < C(A) < C_*$ and $s(A) = \frac{V_0 - V(A)}{V_0} - \frac{C(A)}{C_*} > 0$.
Equivalently, $\frac{V_0 - V(A)}{C(A)} > \frac{V_0}{C_*} > \frac{V(A)}{C_* - C(A)}$.
Setting a two-tier chain $\varnothing \subset A \subset A_*$ with $\Delta V_1 = V_0 - V(A), \Delta C_1 = C(A), \Delta V_2 = V(A), \Delta C_2 = C_* - C(A)$ has strictly decreasing slopes $\Delta V_1/\Delta C_1 > \Delta V_2/\Delta C_2$.
Perturbing $p_1 = p_* + \epsilon \Delta C_2$ and $p_2 = p_* - \epsilon \Delta C_1$ around $p_* = B/C_*$ preserves budget $\sum p_t \Delta C_t = B$ while yielding first-order derivative
\begin{align*}
  \left.\frac{d\mathcal{R}}{d\epsilon}\right|_{\epsilon=0}
  &= -\frac{\Delta V_1 \Delta C_2 - \Delta V_2 \Delta C_1}{p_*^2} \\
  &= -\frac{V_0 C_*}{p_*^2}\, s(A) < 0,
\end{align*}
so a sufficiently small $\epsilon > 0$ strictly lowers risk below $\mathcal{R}_{\mathrm{whole}}$.

\textbf{Necessity ($\Rightarrow$):} Conversely, suppose $s(A) \le 0$ for every non-trivial subset $A$, i.e., $V_0 - V(A) \le \frac{V_0}{C_*} C(A)$ for all $A$.
For any nested chain $\varnothing = A_0 \subset \dots \subset A_m = A_*$ with $p_1 \ge p_2 \ge \dots \ge p_m > 0$, summing by parts and using $p_t^{-1}$ increasing in $t$ alongside $\frac{V_0 - V(A_t)}{C(A_t)} \le \frac{V_0}{C_*}$ shows that $\sum_{t=1}^m \frac{\Delta V_t}{p_t} \ge \frac{V_0}{C_*}\sum_{t=1}^m \frac{\Delta C_t}{p_t}$.
By Jensen's inequality applied to the convex function $x \mapsto 1/x$ with weights $\Delta C_t / C_*$,
\[
  \sum_{t=1}^m \frac{\Delta C_t}{C_*} \frac{1}{p_t} \;\ge\; \frac{C_*}{\sum_{t=1}^m p_t \Delta C_t} = \frac{C_*}{B},
\]
whence $\mathcal{R}(\{A_t, p_t\}) \ge (C_*/B - 1)V_0 = \mathcal{R}_{\mathrm{whole}}$. Thus no multi-tier allocation can strictly beat whole-group continuation.
\end{proof}

% ============================================================================
\section{Supplementary Audit Results}
\label{app:tables}
\begin{figure*}[t]
  \centering
  \includegraphics[width=\textwidth]{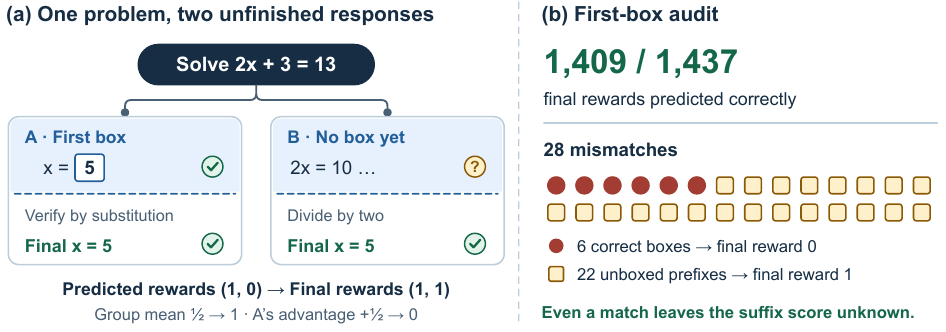}
  \caption{A correct response can lose its advantage. (a) Both responses eventually succeed. Dashed lines mark the cutoff. (b) Each mark is one mismatch between the hard rule and the terminal reward among 1,437 active responses at the 719-token cap (Table~\ref{tab:app_trans}).}
  \label{fig:prefix_example}
\end{figure*}

\paragraph{Prefix example and numerical checks.}
Figure~\ref{fig:prefix_example} illustrates how another response changes the relative credit for a correct prefix. The distinction matters even if a first box predicts its own reward reliably.
\begin{table*}[!t]
\tabsetup\compacttable
\begin{tabular*}{\tablewidth}{@{\extracolsep{\fill}}clccc@{}}
\toprule
\multirow{2.4}{*}{\thead{Sources}} & \multirow{2.4}{*}{\thead{Prior (Brier)}} & \multicolumn{2}{c}{\thead{Reduction in normalized MSE$\uparrow$}} & \multirow{2.4}{*}{\thead{Identical masks}} \\
\cmidrule(lr){3-4}
& & \subhead{Edge $\to$ Pred} & \subhead{Pred $\to$ Split} & \\
\midrule
 & head (0.1050) & 0.00702 [0.0036, 0.0107] & 0.00811 [0.0044, 0.0132]$^\ddagger$ & --- \\
 & state (0.0191) & 0.01191 [0.0075, 0.0169] & 0.00007 [0.0000, 0.0002] & --- \\
\oursrow
\multirow{-3}{*}{\thead{660}} & box (0.0195) & 0.01170 [0.0073, 0.0168] & 0.00006 [0.0000, 0.0002]$^\ddagger$ & 767/768 \\
\midrule
 & head (0.1095) & 0.00697 [0.0025, 0.0115] & 0.00885 [0.0040, 0.0164]$^\ddagger$ & --- \\
 & state (0.0141) & 0.01240 [0.0072, 0.0184] & 0.00001 [-0.0000, 0.0000] & --- \\
\oursrow
\multirow{-3}{*}{\thead{407}} & box (0.0137) & 0.01222 [0.0069, 0.0183] & 0.00000 [0.0000, 0.0000]$^\ddagger$ & 498/498 \\
\bottomrule
\end{tabular*}
\caption{Changing estimators at fixed Nested9 probabilities. Positive values favor the second estimator. Intervals are 95\% except for exploratory 98.75\% Bonferroni intervals ($^\ddagger$). The last column counts groups where Pred and Split agree on every mask.}
\label{tab:priors}
\end{table*}

\begin{table*}[!t]
\tabsetup\densetable
\begin{tabular*}{\tablewidth}{@{\extracolsep{\fill}}clcccccc@{}}
\toprule
\multirow{2.4}{*}{\thead{Src.}} & \multirow{2.4}{*}{\thead{Prior}} & \multicolumn{3}{c}{\thead{Pred minus Split}} & \multicolumn{3}{c}{\thead{Contribution to $I$ by terminal reward}} \\
\cmidrule(lr){3-5}\cmidrule(l){6-8}
& & \subhead{Shared $D_S$} & \subhead{Indep.\ $D_I$} & \subhead{Interaction $I=D_S-D_I$} & \subhead{All wrong} & \subhead{All correct} & \subhead{Mixed} \\
\midrule
 & head & +0.00811 & -0.01453 & +0.02264 [-0.0128, 0.0828]$^\ddagger$ & +0.03479 [+0.0043, +0.0776] & +0.00001 & -0.01216 [-0.0191, -0.0065] \\
 & state & +0.00007 & +0.00340 & -0.00333 & +0.00163 [+0.0011, +0.0023] & 0.00000 & -0.00495 [-0.0101, -0.0014] \\
\oursrow
\multirow{-3}{*}{\thead{660}} & box & +0.00006 & +0.00386 & -0.00380 & 0.00000 [0.0000, 0.0000] & 0.00000 & -0.00380 [-0.0079, -0.0008] \\
\midrule
 & head & +0.00885 & -0.03277 & +0.04162 [-0.0112, 0.1357]$^\ddagger$ & +0.05245 [+0.0056, +0.1206] & +0.00002 & -0.01086 [-0.0170, -0.0051] \\
 & state & +0.00001 & +0.00089 & -0.00087 & +0.00166 [+0.0010, +0.0025] & 0.00000 & -0.00253 [-0.0048, -0.0007] \\
\oursrow
\multirow{-3}{*}{\thead{407}} & box & 0.00000 & +0.00242 & -0.00242 & 0.00000 [0.0000, 0.0000] & 0.00000 & -0.00242 [-0.0044, -0.0009] \\
\bottomrule
\end{tabular*}
\caption{How group composition changes the interaction. Each difference is $R_{\mathrm{Pred}}-R_{\mathrm{Split}}$. The three contributions share the same energy denominator. Counts are 447/1/320 for all sources and 291/1/206 for unseen sources. $^\ddagger$Exploratory 98.75\% Bonferroni intervals. Subgroup intervals are descriptive 95\% intervals.}
\label{tab:interaction}
\end{table*}

\paragraph{Exact scoring.}
With $K=8$, we enumerate at most 256 independent masks or nine shared-threshold masks per group.
Let $X_k = [P_{k,1},\dots,P_{k,8}, U_{k,1},\dots,U_{k,8}] \in \mathbb{R}^{d\times 16}$ and $H_k = X_k^\top X_k \in \mathbb{R}^{16\times 16}$ denote the exact full-parameter Gram matrix for group $k$.
For any estimator returning coefficient vector $\widehat{c}_s(J) = (p(J), u(J)) \in \mathbb{R}^{16}$ against the full target $c^* = (a, a)$, its exact expected squared full-parameter gradient error is
\begin{multline*}
  M_{ks} = \frac{1}{D^2}\sum_J p_s(J)\,\\
  \times \big(\widehat{c}_s(J) - c^*\big)^\top H_k \big(\widehat{c}_s(J) - c^*\big),
\end{multline*}
with target signal energy $\mathcal{E}_k = D^{-2}(c^*)^\top H_k c^*$.

This sum integrates out the sampling decision without Monte Carlo noise. It retains inner products between prefix and suffix scores.

Table~\ref{tab:app_anchor} checks the Gram calculation against explicit backward passes. The identity in Theorem~\ref{thm:split} holds to a maximum absolute error of $6.92\times10^{-16}$ across 2,304 group--prior evaluations (Table~\ref{tab:app_thm2}).

\begin{table*}[t]
\tabsetup\compacttable
\begin{tabular*}{\tablewidth}{@{\extracolsep{\fill}}clcccc@{}}
\toprule
\multirow{2.4}{*}{\thead{Sources}} & \multirow{2.4}{*}{\thead{Excluded seed}}
& \multicolumn{2}{c}{\thead{vs.\ PAIR (97.5\% CI)}} & \multicolumn{2}{c}{\thead{vs.\ Whole9 (97.5\% CI)}} \\
\cmidrule(lr){3-4}\cmidrule(l){5-6}
& & \subhead{Raw} & \subhead{Cost matched} & \subhead{Raw} & \subhead{Cost matched} \\
\midrule
\summaryrow
 & None & 40.59\% [31.57, 46.71] & 40.40\% [31.86, 46.41] & 2.54\% [-1.24, 6.30] & 3.67\% [0.43, 7.02] \\
 & 42 & 37.33\% [31.47, 42.46] & 36.66\% [31.33, 41.63] & 3.06\% [-0.79, 7.34] & 4.20\% [1.30, 7.48] \\
 & 43 & 40.89\% [28.85, 48.49] & 41.71\% [30.64, 48.99] & 3.33\% [-1.67, 8.38] & 4.67\% [0.42, 9.11] \\
\multirow{-4}{*}{\thead{660}} & 44 & 43.59\% [29.37, 52.26] & 42.45\% [28.77, 51.32] & 0.85\% [-4.02, 5.19] & 1.67\% [-2.81, 6.04] \\
\midrule
\summaryrow
 & None & 40.61\% [26.86, 48.69] & 40.88\% [28.23, 48.94] & 2.66\% [-2.65, 8.06] & 3.79\% [-0.77, 8.64] \\
 & 42 & 40.11\% [33.50, 45.72] & 38.63\% [32.64, 44.03] & 3.06\% [-2.88, 9.61] & 5.00\% [0.49, 10.04] \\
 & 43 & 40.56\% [23.56, 50.06] & 41.66\% [26.16, 50.98] & 3.25\% [-3.48, 10.01] & 4.56\% [-1.21, 10.66] \\
\multirow{-4}{*}{\thead{407}} & 44 & 41.23\% [19.02, 53.54] & 41.90\% [21.35, 54.16] & 1.37\% [-5.69, 7.51] & 1.44\% [-4.97, 7.75] \\
\bottomrule
\end{tabular*}
\caption{Nested9 after omitting one seed or matching cost. Cost matching mixes the cheaper policy with Full to equalize expected token counts. The rows excluding no seed use the complete sample for each source scope.}
\label{tab:app_loso}
\end{table*}

\begin{table}[!ht]
\tabsetup
\begin{tabular*}{\tablewidth}{@{\extracolsep{\fill}}clcc@{}}
\toprule
\multirow{2.4}{*}{\thead{Sources}} & \multirow{2.4}{*}{\thead{Policy}} & \multicolumn{2}{c}{\thead{Normalized MSE$\downarrow$}} \\
\cmidrule(l){3-4}
& & \subhead{Learned} & \subhead{First box} \\
\midrule
 & \oursname{Whole9} & 0.6350 & --- \\
\oursrow
\multirow{-2}{*}{\thead{660}} & \oursname{Nested9} & 0.6189 & 0.5644 \\
\midrule
 & \oursname{Whole9} & 0.6283 & --- \\
\oursrow
\multirow{-2}{*}{\thead{407}} & \oursname{Nested9} & 0.6116 & 0.5486 \\
\bottomrule
\end{tabular*}
\caption{Frozen gradient MSE by prior. Dashes mark unreported Whole9+box measurements. Online accuracy is a separate outcome.}
\label{tab:crossed}
\end{table}

\begin{table}[!ht]
\tabsetup\checktable
\begin{tabular*}{\tablewidth}{@{\extracolsep{\fill}}cccccc@{}}
\toprule
\multirow{2.4}{*}{\thead{Seed}} & \multirow{2.4}{*}{\thead{Gate}} & \multirow{2.4}{*}{\thead{NZ / Z}} & \multicolumn{3}{c}{\thead{Gradient errors}} \\
\cmidrule(l){4-6}
& & & \subhead{Rel.\ $L_2$} & \subhead{Batch} & \subhead{Asym.\ norm} \\
\midrule
42 & PASS & 8 / 0 & $2.11\times 10^{-5}$ & $1.68\times 10^{-5}$ & $6.04\times 10^{-7}$ \\
43 & PASS & 2 / 6 & $2.23\times 10^{-5}$ & $1.79\times 10^{-5}$ & $5.69\times 10^{-7}$ \\
44 & PASS & 5 / 3 & $4.09\times 10^{-5}$ & $2.12\times 10^{-5}$ & $7.42\times 10^{-7}$ \\
\bottomrule
\end{tabular*}
\caption{FP32 gradient checks on $F$. NZ / Z counts nonzero and zero targets among the first eight prompts. The relative $L_2$ maximum stays below $10^{-4}$. Zero targets have absolute error 0.0. Peak L20Y memory was 59.35 GiB.}
\label{tab:app_anchor}
\end{table}

\paragraph{Calibration and controls.}
We adapt \mname{PAIR} to the same checkpoints, group size, cutoff and budget. Two prefix heads predict reward and remaining length from a 256-unit hidden layer with layer normalization and SiLU. On active responses from 192 prompts, we minimize squared probability error plus squared log-length error for 20 epochs (AdamW, learning rate 0.001, weight decay 0.01, batch size 64). The other 64 prompts in $H$ select a temperature by Brier score. We fit stratum statistics on $F$, pool strata with fewer than eight examples or zero cost and calibrate on $V$.

In Table~\ref{tab:main_11}, \emph{at-PAIR} and \emph{at-N9} identify which policy supplies the marginal probabilities. \mname{Shared-at-N9} retains pairwise weighting with a common draw. \mname{Whole-match} uses a common probability weighted by predicted suffix lengths. The oracle substitutes realized lengths after unblinding.

\paragraph{Prior and estimator comparisons.}
With the box prior, moving from \mname{Edge} to \mname{Pred} reduces relative risk by 2.031\% $[1.227,3.026]$ on all sources (74 wins, 5 losses, 689 ties) and 2.180\% $[1.173,3.480]$ on unseen sources (53 wins, 2 losses, 443 ties). The learned prior's Brier score on active wrong boxes is 0.5305. Its all-wrong contribution to the interaction is $+0.03479$ $[+0.00433,+0.07756]$ on all sources and $+0.05245$ on unseen sources. The corresponding mixed-group contributions are $-0.01216$ $[-0.01909,-0.00652]$ and $-0.01086$.
The 45.82\% reduction uses \mname{Nested9} probabilities (Table~\ref{tab:crossed}). No direct frozen estimate is available for \mname{Whole9+box}.

% ============================================================================

\paragraph{Compute and replay.}
The frozen audit used 4.7102 GPU-hours on eight NVIDIA L20Y GPUs. It produced 13,824 new responses (5,120,307 tokens) and 1,088 new FP64 $16\times16$ Gram matrices from 11,185 backward passes. We fitted two auxiliary heads on $H$ for seeds 42 and 43 and reused the seed~44 fit. There were no language model updates. All three checkpoints retained their SHA-256 digests, sizes and modification times. A clean replay reproduced 23 summary tables (9,747 rows) with zero numerical discrepancy.

\paragraph{Development data.}
Appendix~\ref{app:pilot} reports the 64-problem pilot separately.

\begin{table}[!ht]
\tabsetup
\begin{tabular*}{\tablewidth}{@{\extracolsep{\fill}}ccccccc@{}}
\toprule
\multirow{2.4}{*}{\thead{Seed}} & \multirow{2.4}{*}{\thead{Stratum}} & \multirow{2.4}{*}{\thead{$A$}} & \multirow{2.4}{*}{\thead{$n_F$}} & \multicolumn{3}{c}{\thead{Tiering score $s(A)$}} \\
\cmidrule(l){5-7}
& & & & \subhead{$F$} & \subhead{$T_{660}$} & \subhead{$T_{407}$} \\
\midrule
 & 1 & 1 & 37 & +0.6913 & +0.0464 & \drop{-0.0418} \\
 & 4 & 2 & 14 & +0.2417 & +0.3767 & +0.4391 \\
\multirow{-3}{*}{\thead{42}} & 6 & 2 & 14 & +0.1505 & \drop{-0.0287} & +0.0019 \\
\midrule
 & 1 & 1 & 39 & +0.0098 & +0.1179 & +0.0369 \\
 & 4 & 2 & 12 & +0.3476 & +0.3972 & +0.3885 \\
 & 7 & 2 & 8 & +0.2903 & +0.3771 & +0.4701 \\
\multirow{-4}{*}{\thead{44}} & 7 & 6 & 8 & +0.1034 & +0.0155 & \drop{-0.0115} \\
\bottomrule
\end{tabular*}
\caption{Transfer of qualifying subsets. $A$ is the subset mask and $n_F$ its fit group count. Of seven positive subsets on $F$, six remain positive on all test sources (85.71\%) and five on unseen sources (71.43\%). Seed~43 selects none.}
\label{tab:app_thm3}
\end{table}

\begin{table}[!ht]
\tabsetup
\begin{tabular*}{\tablewidth}{@{\extracolsep{\fill}}clcccccc@{}}
\toprule
\multirow{2.4}{*}{\thead{Src.}} & \multirow{2.4}{*}{\thead{First box}} & \multirow{2.4}{*}{\thead{$n$}} & \multicolumn{2}{c}{\thead{Reward}} & \multirow{2.4}{*}{\thead{Err.}} & \multicolumn{2}{c}{\thead{Brier$\downarrow$}} \\
\cmidrule(lr){4-5}\cmidrule(l){7-8}
& & & \subhead{0} & \subhead{1} & & \subhead{Head} & \subhead{Box} \\
\midrule
 & Wrong & 184 & 184 & 0 & 0 & \second{0.5305} & \best{0.0000} \\
 & Correct & 839 & 6 & 833 & 6 & \second{0.0418} & \best{0.0072} \\
\multirow{-3}{*}{\thead{660}} & Absent & 414 & 392 & 22 & 22 & \best{0.0440} & \second{0.0531} \\
\midrule
 & Wrong & 135 & 135 & 0 & 0 & \second{0.5299} & \best{0.0000} \\
 & Correct & 543 & 4 & 539 & 4 & \second{0.0395} & \best{0.0074} \\
\multirow{-3}{*}{\thead{407}} & Absent & 270 & 261 & 9 & 9 & \second{0.0401} & \best{0.0333} \\
\bottomrule
\end{tabular*}
\caption{Active responses at the 719-token cap. Err.\ counts hard-rule errors. The learned head has a Brier score of 0.5305 for wrong first boxes on all sources.}
\label{tab:app_trans}
\end{table}

\begin{table}[!ht]
\tabsetup\checktable
\begin{tabular*}{\tablewidth}{@{\extracolsep{\fill}}clcccc@{}}
\toprule
\thead{Src.} & \thead{Prior} & \thead{Squared} & \thead{Cross} & \thead{$D_S$} & \thead{Max.\ error} \\
\midrule
 & head & 0.00545107 & +0.00265740 & 0.00810846 & $3.52\times 10^{-16}$ \\
 & state & 0.00006072 & +0.00001336 & 0.00007408 & $1.47\times 10^{-16}$ \\
\multirow{-3}{*}{\thead{660}} & box & 0.00006003 & -0.00000333 & 0.00005671 & $2.14\times 10^{-17}$ \\
\midrule
 & head & 0.00579299 & +0.00305356 & 0.00884656 & $3.12\times 10^{-17}$ \\
 & state & 0.00000068 & +0.00001370 & 0.00001438 & $3.85\times 10^{-17}$ \\
\multirow{-3}{*}{\thead{407}} & box & 0.00000000 & 0.00000000 & 0.00000000 & $0.00\times 10^{0}$ \\
\bottomrule
\end{tabular*}
\caption{Numerical check of Theorem~\ref{thm:split}. Squared and Cross are the weighted terms in Equation~\eqref{eq:thm2}. The maximum absolute error across 2,304 group--prior pairs is $6.92\times10^{-16}$ ($1.30\times10^{-17}$ for $\mathrm{gap}^2$).}
\label{tab:app_thm2}
\end{table}

% ============================================================================
\section{Online Training Checks}
\label{app:online}
The online comparison passed the initial gradient and smoke tests. Main and supplementary training comprised 1,318 updates and 60,677,961 generated tokens. Held-out evaluation produced 696,256 answers. Total compute was approximately 63.6716 GPU-hours on eight H20-3e GPUs. The original checkpoints remained unchanged. A clean replay reproduced all 19 statistical tables byte for byte, and all 182 files passed integrity checks.

The tests of superiority over \mname{PAIR} and noninferiority to \mname{Full} each required three paired endpoints. Neither test was run. The 97.5\% intervals in Section~\ref{sec:online_e4b} describe only seeds 42 and 43. We did not substitute an earlier checkpoint for seed~44.

\paragraph{Corrections on finished responses.}
If $m_i=y_i$ and $U_i=0$, selection in Algorithm~\ref{alg:whole9box} still yields
\[
 A_{k,i}^{\mathrm{pre}}
 =(y_{k,i}-\bar m_k)-\frac{1}{q_k}(\bar y_k-\bar m_k).
\]
The correction depends on the group's change in mean reward, even when this response's prediction is exact.

\subsection{The Last Six Steps of Seed 44}
\label{app:trip}
No pre-clipping gradient norm exceeded 20 in the 131 updates preceding step~282 of \mname{Whole9+box}. Steps 282--284 then crossed that threshold consecutively (Table~\ref{tab:trip}). The third exceedance activated the gradient safeguard. Steps 282 and 283 were committed. Step~284 was rejected before the optimizer update, so it has no recorded box error rate.

\begin{table}[!ht]
\tabsetup
\begin{tabular*}{\tablewidth}{@{\extracolsep{\fill}}ccccc@{}}
\toprule
\thead{Step} & \thead{Norm} & \thead{Entropy} & \thead{Box errors} & \thead{Streak} \\
\midrule
279 & 7.5408 & 0.9555 & 0/38 (0\%) & 0 \\
280 & 1.8181 & 0.7968 & 0/30 (0\%) & 0 \\
281 & 18.1375 & 0.7303 & 0/24 (0\%) & 0 \\
\midrule
282 & \drop{92.1035} & 0.6350 & 6/44 (13.64\%) & 1 \\
283 & \drop{45.6837} & 0.4379 & 8/24 (33.33\%) & 2 \\
\summaryrow
284 & \drop{35.2233} & 0.4629 & --- & 3 \\
\bottomrule
\end{tabular*}
\caption{Why seed 44 stopped. Streak counts consecutive pre-clipping norms above 20. Step~284 was rejected before the update, leaving the box error rate unrecorded.}
\label{tab:trip}
\end{table}

Policy entropy fell from an initial 1.8762 to 0.4629 at the stop. It remained above the 0.2814 threshold, and the consecutive low-entropy count was zero. The error rate of the box prior rose from 5.28\% over the preceding 131 updates to $14/68=20.59\%$ across steps 282 and 283. We pool counts because the two denominators differ.

Equation~\eqref{eq:whole} relates the squared correction norm to sampling error for a fixed group. The logged norm measures the entire training gradient before clipping. A larger correction could contribute to instability, but these observations do not establish that prior errors caused the gradient spike.

\section{Earlier Cutoffs}
\label{app:cutoff}
We replayed all 6,144 complete responses from the 768 audit groups on CPU. At cap $c$, the rule $\tau_c$ pauses at the first complete nonempty box, token $c$, or the recorded end, whichever comes first. We reused the historical grades without generating or rescoring answers. All three cuts partition the same 2,326,601 tokens. The earlier cuts are exploratory.

\begin{table}[!ht]
\tabsetup
\begin{tabular*}{\tablewidth}{@{\extracolsep{\fill}}lccc@{}}
\toprule
\thead{Token cap} & \thead{719} & \thead{384} & \thead{256} \\
\midrule
Prefix tokens & 1,934,875 & 1,629,460 & 1,289,841 \\
Suffix tokens & 391,726 & 697,141 & 1,036,760 \\
\summaryrow
Suffix share (\%) & 16.84 & 29.96 & 44.56 \\
Suffix per response & 63.76 & 113.47 & 168.74 \\
Expected saving (\%) & 8.42 & 14.98 & 22.28 \\
\midrule
Active responses & 1,437 & 2,446 & 3,632 \\
Active share (\%) & 23.39 & 39.81 & 59.11 \\
Box coverage (\%) & 71.19 & 23.71 & 3.99 \\
Accuracy if boxed (\%) & 99.41 & 99.14 & 100.00 \\
\summaryrow
Active accuracy (\%) & 98.05 & 84.55 & 79.82 \\
Overall accuracy (\%) & 99.54 & 93.85 & 88.07 \\
Positive recall (\%) & 97.43 & 56.37 & 14.27 \\
\midrule
False positives & 6 & 5 & 0 \\
False negatives & 22 & 373 & 733 \\
\summaryrow
Total errors & 28 & 378 & 733 \\
\bottomrule
\end{tabular*}
\caption{Changing the cap on the same responses. Active responses have a nonempty suffix. Expected savings assume uniform continuation with probability $1/2$. Finished responses use their known reward.}
\label{tab:cutoffs}
\end{table}

\paragraph{Denominators.}
Table~\ref{tab:cutoffs} averages suffix length over all responses. Box coverage is the fraction of active responses with a visible box. Conditional accuracy measures agreement among these boxed responses, including correctly predicted failures. Positive recall is the fraction of ultimately correct active responses predicted correct at the cutoff. Because completed responses contribute no errors, overall accuracy obscures how well the rule predicts the unknown outcomes. The active population itself changes with the cutoff.

At $\tau_{384}$, 580 active responses already have a box. Only five of these box grades disagree with the terminal reward, accounting for all five false positives. Of the 1,866 unboxed responses, 373 eventually succeed. Predicting failure whenever a box is missing therefore misses about one success in every five unboxed responses.

\begin{table}[!ht]
\tabsetup
\begin{tabular*}{\tablewidth}{@{\extracolsep{\fill}}lcccc@{}}
\toprule
\multirow{2.4}{*}{\thead{Scope}} & \multicolumn{2}{c}{\thead{384-token cap}} & \multicolumn{2}{c}{\thead{256-token cap}} \\
\cmidrule(lr){2-3}\cmidrule(l){4-5}
& \subhead{Suffix} & \subhead{Acc.} & \subhead{Suffix} & \subhead{Acc.} \\
\midrule
Seed 42 & 32.60 & 84.55 & 46.90 & 80.42 \\
Seed 43 & 21.64 & 83.63 & 36.57 & 78.71 \\
Seed 44 & 33.74 & 85.22 & 48.37 & 80.17 \\
\midrule
\summaryrow
All 660 & 29.96 & 84.55 & 44.56 & 79.82 \\
\summaryrow
Unseen 407 & 30.10 & 84.93 & 44.85 & 80.60 \\
\bottomrule
\end{tabular*}
\caption{Earlier cutoffs by seed and source scope. Suffix is the share of all tokens. Acc.\ is the accuracy on active responses. Both are percentages. The 407 unseen sources are a subset of the 660.}
\label{tab:cutoff_seeds}
\end{table}

\begin{table*}[!t]
\tabsetup
\begin{tabular*}{\tablewidth}{@{\extracolsep{\fill}}cclcccc@{}}
\toprule
\multirow{2.4}{*}{\thead{Sources}} & \multirow{2.4}{*}{\thead{Baseline}} & \multirow{2.4}{*}{\thead{Metric}}
& \multicolumn{2}{c}{\thead{Unboxed reward prior}} & \multicolumn{2}{c}{\thead{Relative reduction (\%)}} \\
\cmidrule(lr){4-5}\cmidrule(l){6-7}
& & & \subhead{Baseline$\downarrow$} & \subhead{Stratum mean (Ours)$\downarrow$} & \subhead{Estimate} & \subhead{95\% CI} \\
\midrule
\multirow{3}{*}{\thead{660}} & \multirow{3}{*}{\thead{Zero}} & Active Brier & \second{0.154538} & \best{0.122492} & 20.74\% & $[14.15,26.30]$ \\
 &  & Active variance & \second{0.131903} & \best{0.121631} & 7.79\% & $[2.66,12.55]$ \\
 &  & Centered variance & \second{0.041992} & \best{0.036442} & 13.22\% & $[7.71,18.00]$ \\
\midrule
\multirow{3}{*}{\thead{407}} & \multirow{3}{*}{\thead{Zero}} & Active Brier & \second{0.150651} & \best{0.119681} & 20.56\% & $[11.52,27.67]$ \\
 &  & Active variance & \second{0.129062} & \best{0.118327} & 8.32\% & $[1.70,14.45]$ \\
 &  & Centered variance & \second{0.042326} & \best{0.036546} & 13.66\% & $[6.43,19.68]$ \\
\midrule
\multirow{3}{*}{\thead{660}} & \multirow{3}{*}{\thead{Global mean}} & Active Brier & \second{0.131182} & \best{0.122492} & 6.62\% & $[2.63,10.58]$ \\
 &  & Active variance & \second{0.129840} & \best{0.121631} & 6.32\% & $[2.22,10.33]$ \\
 &  & Centered variance & \second{0.038131} & \best{0.036442} & 4.43\% & $[0.96,7.84]$ \\
\bottomrule
\end{tabular*}
\caption{What does the prompt stratum add at the 384-token cap? We report $100(1-\mathrm{stratum}/\mathrm{baseline})$ with paired source-clustered intervals. The middle block restricts the hard-rule comparison to globally unseen sources. The final block holds the use of a soft prior fixed and varies the information used to estimate it.}
\label{tab:hybrid_ci}
\end{table*}

Each seed leaves a larger share of tokens after the cutoff and has lower active accuracy at 256 than at 384 (Table~\ref{tab:cutoff_seeds}). The same pattern holds on the globally unseen subset. The pooled rates weight by token and active-response counts, respectively.

\section{Predicting Unboxed Rewards}
\label{app:hybrid}

\paragraph{Construction.}
At $\tau_{384}$, we recompute the nine prompt strata in Section~\ref{sec:method} on the fit and test prefixes. For each seed, $F$ and $T$ have no sources in common. We use the known reward for a finished response and grade the first box for any active response with one. For unboxed active responses we estimate the success rate among unboxed active responses in the same stratum on $F$. An empty stratum falls back to the seed's overall unboxed success rate on $F$ (14 test responses). The global-mean control uses this fallback for every unboxed active response.

\paragraph{Metrics and uncertainty.}
We write the residual as $d_i=y_i-m_i$ throughout. Brier score is the mean of $d_i^2$ over active responses. We also compute their residual variance and the variance of $d_i-\bar d$ after centering within each prompt over all eight responses. We use 20,000 paired bootstrap draws clustered by source across seeds (random seed 20261229). We report exploratory 95\% intervals in Table~\ref{tab:hybrid_ci}.

On active responses, the mean residual changes from $+0.150450$ to $-0.029344$. The hard rule underpredicts success on average, while the stratified rule slightly overpredicts it. The identity
\[
 \mathbb{E}[d_i^2]=\operatorname{Var}(d_i)+\mathbb{E}[d_i]^2
\]
explains why the Brier improvement exceeds the reduction in active variance. Here expectations average over active responses. Across all responses, including finished ones with zero residuals, switching from zero to the stratum mean lowers variance from 0.057936 to 0.048629 (16.06\%).

\begin{table}[!ht]
\tabsetup
\begin{tabular*}{\tablewidth}{@{\extracolsep{\fill}}cccccc@{}}
\toprule
\multirow{2.4}{*}{\thead{Seed}} & \multicolumn{2}{c}{\thead{Active Brier$\downarrow$}} & \multicolumn{3}{c}{\thead{Reduction (\%)}} \\
\cmidrule(lr){2-3}\cmidrule(l){4-6}
& \subhead{Zero} & \subhead{Stratified} & \subhead{Brier} & \subhead{Active} & \subhead{Centered} \\
\midrule
42 & 0.154491 & 0.119146 & 22.88 & 10.41 & 15.18 \\
43 & 0.163743 & 0.122175 & 25.39 & 13.59 & 20.00 \\
44 & 0.147789 & 0.125741 & 14.92 & 7.09 & 5.37 \\
\midrule
\summaryrow
All & 0.154538 & 0.122492 & 20.74 & 7.79 & 13.22 \\
\bottomrule
\end{tabular*}
\caption{Prediction gains by seed at 384 tokens. Active and Centered denote the two residual variance reductions. The pooled row uses all observations.}
\label{tab:hybrid_seeds}
\end{table}

\paragraph{How a shared prediction changes credit.}
Let $z_i=1$ if response $i$ is active and unboxed, and zero otherwise. Replacing the zero prediction by the same fitted probability $\mu_s$ for all such responses in stratum $s$ changes the predicted advantage by
\[
 \tilde a_i^{\,\mathrm{new}}-\tilde a_i^{\,\mathrm{old}}
 =\mu_s(z_i-\bar z).
\]
For the pattern of three unboxed responses in Figure~\ref{fig:method_overview}, this raises each of their predicted advantages by $5\mu_s/8$ and lowers each of the other five by $3\mu_s/8$. If all eight are unboxed, the common shift cancels. A better Brier score on such a group can leave every predicted advantage unchanged.

\newpage
\paragraph{Sensitivity.}
All three point estimates improve on every seed (Table~\ref{tab:hybrid_seeds}). On seed~44, centered variance falls by 5.37\%, but its 95\% interval spans zero ($[-8.01,15.26]\%$). The reduction is 13.22\% on the full set and 13.66\% on its globally unseen subset.

\paragraph{From prediction to gradients.}
Let $C=G-G_0$ under the hard rule. Switching to the stratum mean shifts $G_0$ by
\[
 \Delta G_0=\frac{\mu_s}{D}\sum_i(z_i-\bar z)P_i.
\]
At a fixed completion probability $q$, Equation~\eqref{eq:whole} gives the reduction in conditional gradient MSE as
\[
 (q^{-1}-1)\big(2\langle C,\Delta G_0\rangle-\|\Delta G_0\|^2\big).
\]
A direct comparison at $\tau_{384}$ would need the alignment of $\Delta G_0$ with the full correction, including suffix scores (Equation~\eqref{eq:correction}). Scalar reward errors alone do not determine the sign. Testing whether the change affects gradient spikes, accuracy or elapsed time would require training at matched budgets. The interrupted run in Appendix~\ref{app:trip} used the hard rule at $\tau_{719}$.

\newpage
\section{Development Pilot}
\label{app:pilot}
% ============================================================================

Tables~\ref{tab:app_pilot_main} and~\ref{tab:app_pilot_inter} use split $P$ (512 responses), seed~44 at step~150, $\tau_{719}$, $K=8$, a 50\% suffix budget and a 0.20 floor. The held-out audit excludes all 64 pilot groups.

\begin{table}[H]
\tabsetup
\begin{tabular*}{\tablewidth}{@{\extracolsep{\fill}}lcc@{}}
\toprule
\thead{Policy} & \thead{MSE$\downarrow$} & \thead{Tokens/resp.} \\
\midrule
Full    & 0.000000 & 415.99 \\
\midrule
Uniform & 1.008248 & 365.64 \\
PAIR~\tabcite{pair2026rollout}    & 0.947323 & 366.23 \\
\oursname{Whole9}  & \second{0.690414} & 366.64 \\
\oursrow
\oursname{Nested9} & \best{0.651107} & 367.15 \\
\bottomrule
\end{tabular*}
\caption{Development pilot on 64 problems. Nested9 reduces MSE by 31.27\% $[19.13,43.18]$ vs.\ PAIR and 5.69\% $[-1.56,15.90]$ vs.\ Whole9. Matching costs gives 29.96\% and 4.71\%. The cost spread is 0.223\% of Full.}
\label{tab:app_pilot_main}
\end{table}

\begin{table}[H]
\tabsetup\densetable
\begin{tabular*}{\tablewidth}{@{\extracolsep{\fill}}lccc@{}}
\toprule
\thead{Estimator} & \thead{Indep.\ $R_I$} & \thead{Shared $R_C$} & \thead{$g = R_I - R_C$} \\
\midrule
\shortstack[l]{PAIR\\\tabcite{pair2026rollout}}      & 0.719007 & 0.753915 & $-0.034908$ \\
Edge-AIPW & \second{0.669857} & \second{0.669430} & $+0.000427$ \\
\oursrow
\oursname{Split}     & \best{0.667489} & \best{0.651107} & $+0.016382$ \\
\bottomrule
\end{tabular*}
\caption{Sampling in the development pilot. We fix Nested9 rates and the neural head. Only eight groups receive distinct rates. Edge and Split agree for all masks in 56 groups. Split improves five and worsens three.}
\label{tab:app_pilot_inter}
\end{table}

We obtain $g_{\mathrm{Split}}-g_{\mathrm{PAIR}}=0.051290$ and $g_{\mathrm{Split}}-g_{\mathrm{Edge}}=0.015955$. Split reduces MSE over Edge by 2.74\% $[0.27,6.43]$ under shared draws and 0.35\% under independent draws. On held-out data with learned heads, the interaction changes sign between all-wrong and mixed groups (Table~\ref{tab:interaction}).

\end{document}